\RequirePackage{fix-cm}
\documentclass[conference]{IEEEtran}
\newif\ifIEEEpaper
\IEEEpapertrue
\usepackage{cite}
\usepackage{amsmath,amssymb,amsfonts}
\usepackage{graphicx,textcomp,xcolor,booktabs,array,tabularx,microtype}
\usepackage{tikz}
\usepackage{placeins,float,url}
\usepackage[hidelinks]{hyperref}
\usetikzlibrary{arrows.meta,positioning,calc,fit,shapes.geometric}
\graphicspath{{./}}

\newenvironment{paperwidefigure}{\begin{figure*}[t]}{\end{figure*}}
\newenvironment{paperwidetable}{\begin{table}[t]}{\end{table}}
\newenvironment{keywords}{\begin{IEEEkeywords}}{\end{IEEEkeywords}}
\newcommand{\method}{MU-FIQA}
\newcommand{\up}{$\uparrow$}
\newcommand{\down}{$\downarrow$}
\hypersetup{
 pdftitle={MU-FIQA: Verification-Margin Supervision and Dual-Stream Fusion for Face Image Quality Assessment},
 pdfauthor={Mahesh Rajarapu, Praveen Kumar Chandaliya, Vishnu Chalavadi, Kiran Raja}}
\begin{document}
\title{MU-FIQA: Verification-Margin Supervision and Dual-Stream Fusion for Face Image Quality Assessment}
\author{
\IEEEauthorblockN{Mahesh Rajarapu}
\IEEEauthorblockA{\textit{Indian Institute of Technology}\\
\textit{Tirupati}\\cs25d503@iittp.ac.in}
\and
\IEEEauthorblockN{Praveen Kumar Chandaliya}
\IEEEauthorblockA{\textit{Sardar Vallabhbhai National}\\
\textit{Institute of Technology}\\pkc@aid.svnit.ac.in}
\and
\IEEEauthorblockN{Vishnu Chalavadi}
\IEEEauthorblockA{\textit{Indian Institute of Technology}\\
\textit{Tirupati}\\chalavadivishnu@iittp.ac.in}
\and
\IEEEauthorblockN{Kiran Raja}
\IEEEauthorblockA{\textit{Norwegian University of}\\
\textit{Science and Technology}\\kiran.raja@ntnu.no}
}
\maketitle
\begin{abstract}
Face image quality assessment (FIQA) should predict the utility of a biometric sample rather than only its visual fidelity. We present \method{}, a no-reference FIQA model trained without manual quality labels. Its supervision is a calibrated verification margin: frozen AdaFace IR-101 and ArcFace R50 teachers compare a degraded observation with a leave-one-out prototype of its identity and with its five most similar impostor prototypes. Twelve controlled operators at ten severities form 1.2 million deterministic virtual training samples, generated on demand from 10,000 CASIA-WebFace references. The predictor combines an ArcFace-initialized recognition stream with a Laplacian artifact stream; pooled multi-scale statistics are fused by a compact Transformer and trained with confidence-weighted regression, ranking, correlation, trajectory, and uncertainty losses. The selected model reaches validation Spearman correlation 0.8055. Without benchmark retraining, it ranks first among five methods on XQLFW by normalized error-versus-discard pAUC (0.2170), second on CPLFW (0.0882) and CFP-FP (0.0087), and third on LFW (0.0241). Discarding the lowest-quality 30\% of mated comparisons reduces FNMR by 62.4\%, 70.6\%, and 94.4\% on XQLFW, CPLFW, and CFP-FP, respectively. Evaluation with an additional MagFace matcher retains these ranks. Focused single-seed ablations do not establish the necessity of the artifact stream, trajectory loss, or agreement weighting; two compound-corruption tests retain useful quality-based rejection. Teacher dependence and controlled-capture validity remain unresolved.
\end{abstract}


\section{Introduction}
Face image quality assessment (FIQA) predicts recognition utility: pose, blur, compression, illumination, and occlusion can remove identity evidence. ISO/IEC 29794-5:2025 describes component measurements, distinguished from predicted utility \cite{iso29794-5,iso29794-1,iso2382-37}. We evaluate unconstrained images; controlled/ICAO capture and standards conformance remain outside scope. Nominal degradation severity does not measure identity preservation.

We define quality through verification separation: two frozen recognizers compare degraded observations with genuine and hard-impostor identity prototypes. Training-only calibration maps their margins to $[0,100]$; agreement weights reliability. Our contributions combine these targets with an identity-disjoint deterministic curriculum and a dual-stream statistical-token Transformer trained with five objectives. Inference uses one aligned image. Evaluation combines official protocols, held-out-fold calibration, bootstrap intervals, matcher transfer, component ablations, and compound-corruption tests.

\method{} leads XQLFW by point-estimate pAUC and ranks second on CPLFW/CFP-FP; CR-FIQA(L) leads three benchmarks. Overlapping intervals and shared ArcFace ancestry limit comparative and independence claims.

\section{Related Work}
FIQA predicts matcher-dependent recognition utility. Component measures include illumination, sharpness, resolution, pose, expression, occlusion, and alignment \cite{iso29794-1,iso29794-5,iso2382-37}; their interactions motivate learned prediction \cite{schlett2022survey,merkle2022}. Supervised approaches rank suitability \cite{chen2015rank}, compare human and matcher labels \cite{bestrowden2018}, or learn reference-comparison scores with a VGGFace2-initialized ResNet-50 (FaceQnet) \cite{faceqnet2019,vggface2}.

Embedding approaches use stochastic consistency (SER-FIQ) \cite{serfiq2020}, recognition-trained magnitude (MagFace) \cite{magface2021}, intra-/inter-class distributions (SDD-FIQA) \cite{sddfiqa2021}, or angular classifiability against positive and nearest-negative centres (CR-FIQA) \cite{crfiqa2023}. They generally rely on one embedding model, joint recognition training, or omit controlled perturbation effects. \method{} instead calibrates two frozen teachers' genuine--hard-impostor margins under controlled degradations; agreement weights target reliability and inference uses one aligned image.

\section{Methodology}
\subsection{Identity Prototypes and Verification-Margin Target}

Let
$\mathcal{D}_{\mathrm{clean}}=\{(x_i,c_i)\}_{i=1}^{N}$ denote the clean aligned source, where $x_i$ is an image and $c_i$ its identity. A frozen teacher
$h\in\mathcal{H}=\{A,R\}$, representing AdaFace IR-101~\cite{adaface2022} or ArcFace R50~\cite{arcface2019}, produces an $\ell_2$-normalized embedding
$e_i^h=e^h(x_i)\in\mathbb{R}^{D_h}$, with $\|e_i^h\|_2=1$. For
$I_c=\{j:c_j=c\}$, the leave-one-out genuine prototype is
$p_i^h=\operatorname{norm}((|I_{c_i}|-1)^{-1}
\sum_{j\in I_{c_i},\,j\neq i}e_j^h)$, where
$\operatorname{norm}(v)=v/\|v\|_2$. 

Let $\mathcal{C}_{\mathrm{tr}}$ denote the training identities. For each
$c\in\mathcal{C}_{\mathrm{tr}}$, the fixed cohort prototype is
$\bar p_c^h=\operatorname{norm}(|I_c|^{-1}\sum_{j\in I_c}e_j^h)$.
For degradation operator $k$ and severity $s$, let
$\widetilde{x}_{i,k,s}=T_k(x_i;s)$ and
$z_{i,k,s}^h=e^h(\widetilde{x}_{i,k,s})$. Genuine similarity is
$g_{i,k,s}^h=(z_{i,k,s}^h)^\top p_i^h$. Let
$\mathcal{N}_{i,k,s}^h$ contain the $K=5$ cohort prototypes most similar to $z_{i,k,s}^h$, excluding the true identity when present. The hard-impostor similarity is
$n_{i,k,s}^h=K^{-1}\sum_{p\in\mathcal{N}_{i,k,s}^h}
(z_{i,k,s}^h)^\top p$.

The raw verification margin is
$m_{i,k,s}^h=g_{i,k,s}^h-n_{i,k,s}^h$; higher margins indicate better genuine--impostor separation. Teachers are calibrated separately. Let $\ell_h$ and $u_h$ denote the 5th and 95th percentiles of clean training margins for teacher $h$, and define
$[a]_0^1=\min(1,\max(0,a))$. The calibrated teacher score, final quality target, and teacher agreement are
\begin{equation}
\begin{aligned}
t_{i,k,s}^h
&=\left[\frac{m_{i,k,s}^h-\ell_h}{u_h-\ell_h}\right]_0^1,\\[-2pt]
y_{i,k,s}
&=100\,\frac{t_{i,k,s}^{A}+t_{i,k,s}^{R}}{2},\\
r_{i,k,s}&=1-\left|t_{i,k,s}^{A}-t_{i,k,s}^{R}\right|.
\end{aligned}
\label{eq:target}
\end{equation}
Targets $y\in[0,100]$ encode ensemble utility and $r\in[0,1]$ reliability. Cohorts and percentiles use only training identities and remain fixed for validation. Inference uses one aligned image without teachers, prototypes, identity labels, or degradation parameters.

\subsection{Controlled virtual curriculum}
The 12 operators in Table~\ref{tab:degradations} use ten severities $s\in\{0.1,\ldots,1.0\}$, yielding $10{,}000\times12\times10=1.2$ million on-demand recipes without stored degraded pixels. Random parameters hash the global seed, identity, source path, operator, and severity. Each trajectory fixes the reference and operator across ten levels; measured targets determine ordering. Training excludes compound degradations, tested in Sec.~\ref{sec:camera-ready}.

\begin{table}[tb]
\centering\small
\caption{Controlled degradation curriculum; $s\in\{0.1,\ldots,1.0\}$.}
\label{tab:degradations}
\begin{tabularx}{\linewidth}{@{}lX@{}}
\toprule
Family & Operators and controls \\
\midrule
Noise/blur
& Gaussian noise ($\sigma=2+48s$), Gaussian blur
($\sigma=0.2+4.8s$), horizontal motion blur.\\
Compression/resolution
& JPEG quality $95-90s$; downsampling by
$\max(0.08,1-0.9s)$ and resizing back.\\
Photometric
& Brightness ($\pm0.75s$), contrast ($\pm0.8s$),
gamma, hue/saturation jitter.\\
Geometry/occlusion
& Affine rotation up to $\pm25s$ degrees; black or
mean-colour erasing with area $(0.02+0.38s)HW$.\\
\bottomrule
\end{tabularx}
\end{table}

\begin{paperwidefigure}
\centering
\resizebox{\linewidth}{!}{\begingroup
\sffamily
\definecolor{trainblue}{HTML}{2364A3}
\definecolor{methodgreen}{HTML}{318B55}
\definecolor{degradeorange}{HTML}{E87524}
\definecolor{evalpurple}{HTML}{7653A6}
\definecolor{softblue}{HTML}{F3F8FD}
\definecolor{softgreen}{HTML}{F3FAF5}
\definecolor{softorange}{HTML}{FFF7EF}
\definecolor{softpurple}{HTML}{F7F3FB}
\definecolor{ink}{HTML}{222222}
\tikzset{
 font=\sffamily\fontsize{8.6}{9.8}\selectfont,>={Latex[length=2.1mm,width=1.25mm]},
 flow/.style={-Latex,draw=ink,line width=.62pt},
 supervision/.style={-Latex,draw=evalpurple,line width=.7pt,dashed},
 fixedflow/.style={-Latex,draw=gray!78,line width=.55pt,dashed},
 panel/.style={rounded corners=1.2mm,line width=.72pt,inner sep=1.5mm},
 card/.style={rounded corners=.8mm,draw=black!55,line width=.48pt,fill=white,inner sep=1.0mm},
 num/.style={circle,fill=trainblue,text=white,font=\sffamily\bfseries\fontsize{8}{8}\selectfont,minimum size=3.2mm,inner sep=0pt},
 stage/.style={font=\sffamily\bfseries\fontsize{9}{10}\selectfont,text=ink},
 tinylabel/.style={font=\sffamily\fontsize{6.4}{7.1}\selectfont,text=ink,align=center},
 minilabel/.style={font=\sffamily\fontsize{7.1}{8.0}\selectfont,text=ink,align=center},
 legendlabel/.style={font=\sffamily\fontsize{5.8}{6.4}\selectfont,text=ink,anchor=west}}

\def\mufaceglyphvar#1#2#3#4{\begin{scope}[shift={#1},scale=#2]
 \fill[black!7] (-.43,-.53) rectangle (.43,.53);
 \fill[#4] (-.32,.10) arc[start angle=180,end angle=0,radius=.32] -- (.32,.25) arc[start angle=0,end angle=180,x radius=.32,y radius=.24] -- cycle;
 \fill[#3] (0,0) ellipse (.27 and .34); \fill[ink] (-.11,.05) circle (.018); \fill[ink] (.11,.05) circle (.018);
 \draw[ink,line width=.18pt] (-.08,-.13) .. controls (0,-.17) .. (.08,-.13);\end{scope}}

\begin{tikzpicture}[x=1cm,y=1cm]
\path[use as bounding box] (0,1.68) rectangle (17.8,11.5);

% TRAINING DATA ROW
\node[font=\sffamily\bfseries\fontsize{8.5}{9}\selectfont,text=trainblue,anchor=west] at (.15,11.28) {TRAINING PHASE};
\node[panel,draw=trainblue,fill=softblue,minimum width=3.05cm,minimum height=2.35cm,anchor=north west] (data) at (.15,11.07) {};
\node[num,anchor=north west] at (.30,10.89) {1}; \node[stage,anchor=north west] at (.72,10.91) {CASIA-WebFace};
\mufaceglyphvar{(.82,9.95)}{.60}{orange!25!brown}{brown!55!black}
\mufaceglyphvar{(1.48,9.95)}{.60}{brown!42}{black!82}
\mufaceglyphvar{(2.14,9.95)}{.60}{orange!18!brown}{brown!75!black}
\node[tinylabel,align=center] at (1.78,9.13)
{490,623 images\\10,572 identities};
\node[panel,draw=trainblue,fill=softblue,minimum width=3.45cm,minimum height=2.35cm,anchor=north west] (split) at (3.50,11.07) {};
\node[num,anchor=north west] at (3.50,10.89) {2}; \node[stage,anchor=north west] at (4.02,10.91) {Identity-level split};
\draw[rounded corners=.55mm,draw=trainblue!65,fill=white,line width=.45pt] (4.00,9.36) rectangle (6.90,10.48);
\draw[trainblue!35,line width=.35pt] (4.00,10.20)--(6.90,10.20);
\draw[trainblue!20,line width=.30pt] (4.00,9.92)--(6.90,9.92);
\draw[trainblue!20,line width=.30pt] (4.00,9.64)--(6.90,9.64);
\draw[trainblue!20,line width=.30pt] (4.85,9.36)--(4.85,10.48);
\draw[trainblue!20,line width=.30pt] (5.75,9.36)--(5.75,10.48);
\fill[trainblue!8,rounded corners=.45mm] (4.00,10.20) rectangle (6.90,10.48);
\node[font=\sffamily\bfseries\fontsize{6.2}{6.8}\selectfont,text=ink] at (4.43,10.34) {Split};
\node[font=\sffamily\bfseries\fontsize{6.2}{6.8}\selectfont,text=ink] at (5.30,10.34) {IDs};
\node[font=\sffamily\bfseries\fontsize{6.2}{6.8}\selectfont,text=ink] at (6.33,10.34) {Images};
\node[font=\sffamily\fontsize{6.45}{7.0}\selectfont,text=ink] at (4.43,10.05) {Train};
\node[font=\sffamily\fontsize{6.45}{7.0}\selectfont,text=ink] at (5.30,10.05) {2,100};
\node[font=\sffamily\fontsize{6.45}{7.0}\selectfont,text=ink] at (6.33,10.05) {10,500};
\node[font=\sffamily\fontsize{6.45}{7.0}\selectfont,text=ink] at (4.43,9.78) {Val.};
\node[font=\sffamily\fontsize{6.45}{7.0}\selectfont,text=ink] at (5.30,9.78) {300};
\node[font=\sffamily\fontsize{6.45}{7.0}\selectfont,text=ink] at (6.33,9.78) {1,500};
\node[font=\sffamily\fontsize{6.45}{7.0}\selectfont,text=ink] at (4.43,9.50) {Test};
\node[font=\sffamily\fontsize{6.45}{7.0}\selectfont,text=ink] at (5.30,9.50) {600};
\node[font=\sffamily\fontsize{6.45}{7.0}\selectfont,text=ink] at (6.33,9.50) {3,000};
\node[tinylabel] at (5.45,9.16) {No identity overlap}; \draw[flow] (data.east)--(split.west);

\node[panel,draw=degradeorange,fill=softorange,minimum width=4.25cm,minimum height=2.35cm,anchor=north west] (deg) at (7.20,11.07) {};
\node[num,fill=degradeorange,anchor=north west] at (7.35,10.89) {3}; \node[stage,anchor=north west] at (7.77,10.91) {Virtual degradations};
\node[tinylabel,text width=3.65cm,align=left,anchor=north west] at (7.50,10.43) {12 operators $\times$ 10 severity levels\\Noise, blur, motion, JPEG, resolution,\\photometric, affine, and occlusion};
\node[rounded corners=.7mm,fill=degradeorange,text=white,font=\sffamily\bfseries\fontsize{8.2}{8.8}\selectfont,minimum width=3.2cm,minimum height=.44cm] at (9.32,9.15) {1.2M on-the-fly samples};
\draw[flow] (split.east)--(deg.west);

\node[panel,draw=methodgreen,fill=softgreen,dashed,minimum width=5.95cm,minimum height=2.35cm,anchor=north west] (targetbox) at (11.70,11.07) {};
\node[font=\sffamily\bfseries\fontsize{8.5}{9}\selectfont,text=methodgreen,anchor=south] at (14.675,11.15) {OUR METHOD: TARGET CONSTRUCTION};
\node[num,fill=methodgreen,anchor=north west] at (11.87,10.89) {4};
\node[card,draw=evalpurple,text width=1.35cm,tinylabel] (teachers) at (12.85,10.18) {\textbf{Frozen teachers}\\AdaFace + ArcFace};
\node[card,draw=methodgreen,text width=1.45cm,tinylabel] (margin) at (14.68,10.18) {\textbf{Verification margin}\\genuine $-$ top-5 impostors};
\node[card,draw=methodgreen,text width=1.35cm,tinylabel] (target) at (16.50,10.18) {\textbf{Target}\\calibrated mean + agreement};
\draw[fixedflow] (teachers)--(margin); \draw[flow,draw=methodgreen] (margin)--(target);
\node[tinylabel,align=center] at (14.68,9.18) {leave-one-out genuine prototype\\train-only 5--95\% calibration};
\draw[flow] (deg.east)--(targetbox.west);

% ARCHITECTURE ROW
\node[font=\sffamily\bfseries\fontsize{8.5}{9}\selectfont,text=methodgreen,anchor=west] at (.15,8.38) {MU-FIQA ARCHITECTURE};
\draw[methodgreen,line width=.45pt] (.15,8.24)--(17.65,8.24);

% Increased panel height to keep both streams fully inside the design block
\node[panel,draw=methodgreen,fill=softgreen,minimum width=17.50cm,minimum height=2.78cm,anchor=north west] (arch) at (.15,8.08) {};
\node[num,fill=methodgreen,anchor=north west] at (.32,7.90) {5};

% Enlarged and emphasized loss function
\node[
    rounded corners=.7mm,
    draw=methodgreen!55,
    fill=white,
    inner xsep=1.4mm,
    inner ysep=.75mm,
    font=\sffamily\bfseries\fontsize{7.3}{7.8}\selectfont,
    text=ink
] (loss) at (10.85,7.74)
{$\mathcal{L}_{reg}+0.15\mathcal{L}_{rank}+0.10\mathcal{L}_{corr}+0.10\mathcal{L}_{traj}+0.02\mathcal{L}_{unc}$};

\node[
    card,
    draw=trainblue,
    minimum width=2.25cm,
    minimum height=1.18cm,
    text width=1.95cm,
    minilabel
] (input) at (1.70,6.90)
{\textbf{Aligned face}\\single-image input};

% Recognition stream moved upward
\node[
    card,
    draw=trainblue,
    minimum width=2.60cm,
    minimum height=.92cm,
    text width=2.28cm,
    minilabel
] (rec) at (4.95,7.22)
{\textbf{Recognition stream}\\ArcFace IResNet-50\\4 multi-scale maps};

% Artifact stream moved downward to prevent overlap
\node[
    card,
    draw=degradeorange,
    minimum width=2.60cm,
    minimum height=.92cm,
    text width=2.28cm,
    minilabel
] (art) at (4.95,6.02)
{\textbf{Artifact stream}\\Laplacian residual\\3 depthwise blocks};

\node[
    card,
    draw=methodgreen,
    minimum width=2.78cm,
    minimum height=1.32cm,
    text width=2.42cm,
    minilabel
] (stats) at (8.50,6.69)
{\textbf{Seven statistic tokens}\\means + standard deviations\\192-D representation};

\node[
    card,
    draw=methodgreen,
    minimum width=2.72cm,
    minimum height=1.32cm,
    text width=2.34cm,
    minilabel
] (trans) at (11.95,6.69)
{\textbf{Transformer fusion}\\2 layers / 6 heads\\learnable CLS token};

\node[
    card,
    draw=methodgreen,
    minimum width=2.52cm,
    minimum height=1.32cm,
    text width=2.12cm,
    minilabel
] (head) at (15.27,6.69)
{\textbf{Prediction head}\\quality $q$ + uncertainty\\EMA weights};

\draw[flow] (input.east)--++(.42,0)|-(rec.west);
\draw[flow] (input.east)--++(.42,0)|-(art.west);
\draw[flow] (rec.east)--(stats.west);
\draw[flow] (art.east)--(stats.west);
\draw[flow] (stats.east)--(trans.west);
\draw[flow] (trans.east)--(head.west);

\draw[supervision] (targetbox.south)--++(0,-.34)-|(loss.north);
\draw[supervision] (loss.south)--++(0,-.05)-|(head.north);

% COMPACT BENCHMARK ROW
\node[
  font=\sffamily\bfseries\fontsize{8.5}{9}\selectfont,
  text=trainblue,anchor=west
] at (.15,5.12) {BENCHMARKING PHASE};

\draw[trainblue,line width=.45pt] (.15,4.98)--(17.65,4.98);

% Stage 6: unseen protocols
\node[
  panel,draw=trainblue,fill=softblue,
  minimum width=3.20cm,minimum height=2.32cm,
  anchor=north west
] (bench) at (.15,4.84) {};

\node[num,anchor=north west] at (.30,4.68) {6};
\node[stage,anchor=north west] at (.72,4.70) {Unseen protocols};

\mufaceglyphvar{(.90,3.86)}{.46}{orange!25!brown}{brown!60!black}
\mufaceglyphvar{(1.50,3.86)}{.46}{brown!45}{black!85}
\mufaceglyphvar{(2.10,3.86)}{.46}{orange!18!brown}{brown!78!black}

\node[minilabel] at (1.67,3.20)
  {LFW $\cdot$ XQLFW\\CPLFW $\cdot$ CFP-FP};
\node[tinylabel] at (1.67,2.69)
  {No benchmark retraining};

% Stage 7: alignment
\node[
  panel,draw=black!55,fill=white,
  minimum width=3.20cm,minimum height=2.32cm,
  anchor=north west
] (align) at (3.72,4.84) {};

\node[num,anchor=north west] at (3.87,4.68) {7};
\node[stage,anchor=north west] at (4.29,4.70)
  {Prepare and align};

\node[
  card,draw=trainblue,minilabel,
  minimum width=1.75cm
] at (5.24,3.74)
  {\textbf{Canonical crop}};

\node[tinylabel] at (5.24,3.08)
  {detector or supplied\\five landmarks};

\draw[flow] (bench.east)--(align.west);

% Stage 8: quality prediction
\node[
  panel,draw=methodgreen,fill=softgreen,
  minimum width=3.05cm,minimum height=2.32cm,
  anchor=north west
] (score) at (7.29,4.84) {};

\node[num,fill=methodgreen,anchor=north west] at (7.44,4.68) {8};
\node[stage,anchor=north west] at (7.86,4.70)
  {Predict quality};

\node[
  card,draw=methodgreen,minilabel,
  minimum width=1.82cm
] at (8.81,3.74)
  {\textbf{MU-FIQA score} $q$};

\node[tinylabel] at (8.81,3.08)
  {$q_{\mathrm{pair}}=\min(q_1,q_2)$\\discard low quality first};

\draw[flow] (align.east)--(score.west);

% Stage 9: face verification
\node[
  panel,draw=black!55,fill=white,
  minimum width=3.05cm,minimum height=2.32cm,
  anchor=north west
] (verify) at (10.86,4.84) {};

\node[num,anchor=north west] at (11.01,4.68) {9};
\node[stage,anchor=north west] at (11.43,4.70)
  {Face verification};

\node[
  card,draw=evalpurple,fill=softpurple,minilabel,
  minimum width=1.82cm
] at (12.38,3.74)
  {\textbf{Fixed ArcFace R50}};

\node[tinylabel] at (12.38,3.08)
  {cosine similarity\\10-fold thresholds};

\draw[flow] (score.east)--(verify.west);

% Stage 10: EDC evaluation
\node[
  panel,draw=evalpurple,fill=softpurple,
  minimum width=3.22cm,minimum height=2.32cm,
  anchor=north west
] (edc) at (14.43,4.84) {};

\node[num,fill=evalpurple,anchor=north west] at (14.58,4.68) {10};
\node[stage,anchor=north west] at (15.00,4.70)
  {EDC evaluation};

\draw[->,black!65,line width=.4pt]
  (14.95,3.15)--(17.18,3.15)
  node[
    below left,
    font=\sffamily\fontsize{5.5}{6}\selectfont
  ] {discard};

\draw[->,black!65,line width=.4pt]
  (14.95,3.15)--(14.95,4.07)
  node[
    above right,
    font=\sffamily\fontsize{5.5}{6}\selectfont
  ] {FNMR};

\draw[methodgreen,line width=.75pt]
  (15.01,4.00)
  .. controls (15.62,3.68) and (16.35,3.31) ..
  (17.10,3.21);

\node[tinylabel,text width=2.85cm] at (16.04,2.76)
  {FMR $=0.1\%$\\pAUC $\downarrow$ $\cdot$ 95\% CI};

\draw[flow] (verify.east)--(edc.west);

% COMPACT LEGEND
\draw[
  rounded corners=.25mm,
  draw=trainblue,
  fill=softblue
] (.25,1.91) rectangle (.53,2.09);
\node[legendlabel] at (.63,2.00)
  {data / preprocessing};

\draw[
  rounded corners=.25mm,
  draw=degradeorange,
  fill=softorange
] (3.18,1.91) rectangle (3.46,2.09);
\node[legendlabel] at (3.56,2.00)
  {controlled degradations};

\draw[
  rounded corners=.25mm,
  draw=evalpurple,
  fill=softpurple
] (6.48,1.91) rectangle (6.76,2.09);
\node[legendlabel] at (6.86,2.00)
  {frozen teacher / evaluator};

\draw[
  rounded corners=.25mm,
  draw=methodgreen,
  fill=softgreen
] (10.08,1.91) rectangle (10.36,2.09);
\node[legendlabel] at (10.46,2.00)
  {proposed / trainable};

\draw[flow] (13.00,2.00)--(13.70,2.00);
\node[legendlabel] at (13.80,2.00)
  {main flow};

\draw[supervision] (15.45,2.00)--(16.15,2.00);
\node[legendlabel] at (16.25,2.00)
  {supervision};

\end{tikzpicture}
\endgroup
}
\caption{\method{} training and evaluation. Dashed paths denote frozen teachers or supervision; external protocols are never used for training.}
\label{fig:pipeline}
\end{paperwidefigure}

\subsection{Dual-stream verification-margin Transformer}
The 44.9M-parameter predictor uses two streams: an ArcFace-initialized IResNet-50 for recognition features and a Laplacian branch for high-frequency degradation artifacts. Statistics from four recognition and three artifact feature maps are projected into seven 192-dimensional tokens and fused with a learnable token by a two-layer, six-head Transformer \cite{vaswani2017}. The model jointly predicts normalized quality and uncertainty, using only horizontal flipping as additional augmentation.

\subsection{Learning objective}
Let $t_i=y_i/100$. Confidence-weighted SmoothL1 regression is
\begin{equation}
\mathcal L_{\rm reg}=\frac{1}{B}\sum_i(0.5+0.5r_i)\,
\operatorname{SmoothL1}(q_i,t_i).
\end{equation}
The ranking loss samples ordered pairs $\mathcal P_B=\{(i,j):t_i>t_j\}$ and applies margin $\delta_r=0.03$:
\begin{equation}
\mathcal L_{\rm rank}=\frac{1}{|\mathcal P_B|}\sum_{(i,j)\in\mathcal P_B}
\max(0,\delta_r-q_i+q_j).
\end{equation}
Batchwise linear association is encouraged by $\mathcal L_{\rm corr}=1-\operatorname{corr}(q,t)$. For adjacent samples within a fixed image--operator trajectory, $\mathcal L_{\rm traj}$ applies the same hinge construction with margin $0.02$, ordering each pair by its measured target rather than by nominal severity. Finally, $\mathcal L_{\rm unc}$ regresses $\sigma(v_i)$ toward the detached square root of its pointwise SmoothL1 error. The complete objective is
\begin{equation}
\begin{aligned}
\mathcal L={}&\mathcal L_{\rm reg}+0.15\mathcal L_{\rm rank}+0.10\mathcal L_{\rm corr}\\
&+0.10\mathcal L_{\rm traj}+0.02\mathcal L_{\rm unc}.
\end{aligned}
\label{eq:loss}
\end{equation}
AdamW uses learning rates $2\times10^{-5}$ for the adaptable recognition stages and $2\times10^{-4}$ for new modules, weight decay $2\times10^{-4}$, cosine decay, mixed precision, and gradient clipping at 1. An exponential moving average (EMA, decay 0.999) supplies validation and test weights.

\section{Experimental Protocol}

\subsection{Training and model selection}
CASIA-WebFace contains 490,623 decoded images from 10,572 identities \cite{casiawebface}. Seed 42 selects 3,000 identities with five aligned images each: disjoint training/validation/test splits contain 2,100/300/600 identities (10,500/1,500/3,000 images). Training uses 10,000 references from 2,000 identities (120,000 trajectories; 1.2 million samples), eight epochs, and batches of 12 trajectories (120 images). Validation renders 18,000 observations: one image per validation identity, 12 operators, five severities; targets use Eq.~\eqref{eq:target}. We selected the checkpoint minimizing $\mathcal{L}_{\mathrm{val}}+0.05(1-\rho)$, where $\rho$ is validation Spearman correlation. Warm FP32 model-only inference on an RTX 2080 Ti measured 568 images/s and 942 MiB allocated memory at batch 8, excluding decoding/transfers; no matched baseline cost study was conducted.

\subsection{External benchmarks}
Official protocols cover four benchmarks (Table~\ref{tab:data}) \cite{lfw2007,xqlfw2021,cplfw2018,cfp2016}. LFW is five-point aligned using SCRFD, with MTCNN rescuing 11 detection failures; CPLFW uses supplied five-point landmarks and XQLFW its official aligned release. CFP-FP is decoded from the standard InsightFace binary and deduplicated by encoded-image hash. External images never enter targets, training, or selection.

\begin{table}[tb]
\centering
\caption{External protocols and fixed ArcFace checks: mean 10-fold accuracy (\%) and FNMR (\%) at target FMR $=0.1\%$ before discard.}
\label{tab:data}
\begin{tabular}{@{}lrrrr@{}}
\toprule
Set & Images & M/NM pairs & Acc.\up & FNMR\down \\
\midrule
LFW~\cite{lfw2007}     & 7,701 & 3,000/3,000 & 98.22 & 3.53 \\
XQLFW~\cite{xqlfw2021} & 7,263 & 3,000/3,000 & 91.65 & 31.13 \\
CPLFW~\cite{cplfw2018} & 5,984 & 3,000/3,000 & 94.23 & 16.33 \\
CFP-FP~\cite{cfp2016}  & 5,890 & 3,500/3,500 & 97.31 & 5.11 \\
\bottomrule
\end{tabular}
\end{table}

\subsection{Methods and EDC}
We compare \method{} with released FaceQnet-v1, MagFace, and CR-FIQA(L) models and SER-FIQ using 100 stochastic passes. Only rankings are compared across score scales. A frozen WebFace600K-trained ArcFace R50 \cite{arcface2019} supplies verification similarities; its architecture matches one target teacher.

For each held-out fold, the target-FMR $0.001$ threshold is calibrated from the other nine folds' non-mated comparisons. Held-out ArcFace FMR is $0.1429\%$ on CFP-FP and $0.1\%$ elsewhere. With pair quality $q_{ij}=\min(q_i,q_j)$, discarding the lowest-quality mated fraction $d$ gives
\begin{equation}
\begin{aligned}
\widehat{\operatorname{FNMR}}(d)&=|K_d|^{-1}
\sum_{n\in K_d}\mathbf{1}[z_n<\tau_{f(n)}],\\
\operatorname{pAUC}_{0:0.3}&=\frac{1}{0.3}
\int_0^{0.3}\operatorname{FNMR}(d)\,\mathrm{d}d .
\end{aligned}
\label{eq:fnmrdiscard}
\end{equation}
where $z_n$ is cosine similarity and $\tau_{f(n)}$ excludes fold $f(n)$ during calibration. Lower pAUC is better and is approximated at 31 equally spaced discard points \cite{schlett2023}. Confidence intervals use 1,000 fold-stratified bootstrap resamples of mated pairs. Images, embeddings, thresholds, pair quality, and discard grids are shared.
\section{Results and Discussion}

\subsection{Training behaviour}
Validation plateaued near $\rho=0.80$ despite decreasing training loss. Selection chose epoch-5 EMA ($\rho=0.8055$, loss $0.01625$, criterion $0.02597$).

\subsection{External recognition utility}
Table~\ref{tab:arcface-edc} gives exact EDC results. Zero-discard FNMR is common to all methods because quality changes only the rejection order.

\begin{paperwidetable}
\centering
\caption{ArcFace EDC: fractional FNMR at 30\% discard, pAUC, and 95\% CI. Zero-discard FNMR is .03533/.31133/.16333/.05114 for LFW/XQLFW/CPLFW/CFP-FP, respectively.}
\label{tab:arcface-edc}
\begin{tabular}{@{}llrrr@{}}
\toprule
Set & Method & FNMR$_{30}$ $\downarrow$ & pAUC $\downarrow$ & 95\% CI \\
\midrule
LFW & CR-FIQA(L)&.01524&\textbf{.02027}&[.01545,.02545] \\
 & MagFace&\textbf{.01429}&.02110&[.01632,.02639] \\
 & \method{}&.02143&.02411&[.01883,.02991] \\
 & FaceQnet-v1&.02619&.02887&[.02317,.03544] \\
 & SER-FIQ&.02905&.02988&[.02361,.03623] \\
\midrule
XQLFW & \method{}&\textbf{.11714}&\textbf{.21699}&[.19948,.23396] \\
 & SER-FIQ&.13476&.22821&[.21196,.24613] \\
 & CR-FIQA(L)&.15095&.22997&[.21381,.24733] \\
 & MagFace&.26714&.28440&[.26680,.30160] \\
 & FaceQnet-v1&.35857&.33502&[.31712,.35321] \\
\midrule
CPLFW & CR-FIQA(L)&\textbf{.04810}&\textbf{.08545}&[.07577,.09595] \\
 & \method{}&\textbf{.04810}&.08815&[.07789,.09862] \\
 & MagFace&.06286&.10193&[.09063,.11342] \\
 & SER-FIQ&.10000&.11701&[.10455,.12930] \\
 & FaceQnet-v1&.12286&.14022&[.12741,.15374] \\
\midrule
CFP-FP & CR-FIQA(L)&\textbf{.00245}&\textbf{.00834}&[.00598,.01095] \\
 & \method{}&.00286&.00870&[.00633,.01144] \\
 & MagFace&.00653&.01583&[.01231,.01959] \\
 & SER-FIQ&.01184&.01640&[.01236,.02063] \\
 & FaceQnet-v1&.05755&.05211&[.04499,.05989] \\
\bottomrule
\end{tabular}
\end{paperwidetable}

LFW is nearly saturated at 3.53\% FNMR; at 30\% discard, \method{} reduces it by 39.4\%, while CR-FIQA(L) and MagFace yield the best pAUC and endpoint. On XQLFW, \method{} leads both criteria, reducing FNMR from 31.13\% to 11.71\% (62.4\%), with overlapping marginal intervals for SER-FIQ and CR-FIQA(L). These intervals describe individual estimates; paired ArcFace differences were not evaluated.

\ifIEEEpaper
\begin{figure}[t]
\centering
% Reflow the same four panels into 2x2; native image dimensions are 1046.16x308.52 bp.
\includegraphics[width=.49\linewidth,trim=0bp 30bp 784.62bp 0bp,clip]{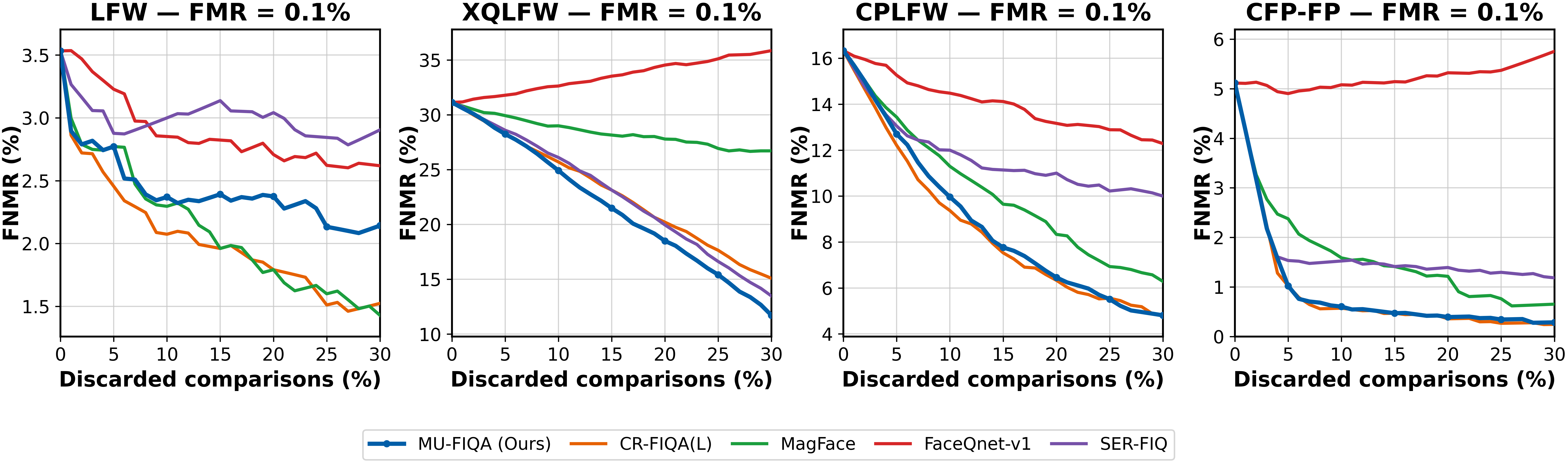}\hfill
\includegraphics[width=.49\linewidth,trim=261.54bp 30bp 523.08bp 0bp,clip]{tmpfornumbers/mu_fiqa_edc_four_datasets_1x4_balanced_spacing.png}\\
\includegraphics[width=.49\linewidth,trim=523.08bp 30bp 261.54bp 0bp,clip]{tmpfornumbers/mu_fiqa_edc_four_datasets_1x4_balanced_spacing.png}\hfill
\includegraphics[width=.49\linewidth,trim=784.62bp 30bp 0bp 0bp,clip]{tmpfornumbers/mu_fiqa_edc_four_datasets_1x4_balanced_spacing.png}
\begin{tabular}{@{}ll@{}}
\textcolor[HTML]{0072B2}{\rule{1em}{.7pt}} MU-FIQA & \textcolor[HTML]{D55E00}{\rule{1em}{.7pt}} CR-FIQA(L)\\
\textcolor[HTML]{009E73}{\rule{1em}{.7pt}} MagFace & \textcolor[HTML]{D62728}{\rule{1em}{.7pt}} FaceQnet-v1\\
\textcolor[HTML]{9467BD}{\rule{1em}{.7pt}} SER-FIQ &
\end{tabular}
\caption{EDC curves (target FMR $0.1\%$). Lower is better; axes are independently zoomed.}
\label{fig:edc}
\end{figure}
\else
\begin{paperwidefigure}
\centering
\includegraphics[width=\linewidth]{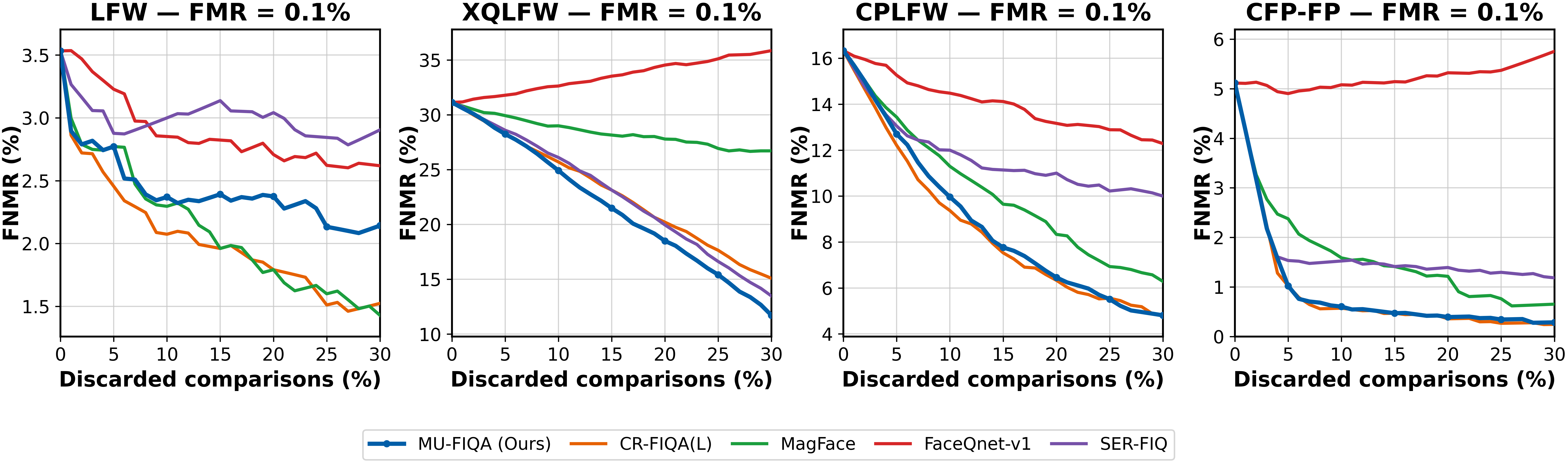}
\caption{EDC curves (target FMR $0.1\%$). Lower is better; axes are independently zoomed.}
\label{fig:edc}
\end{paperwidefigure}
\fi

On CPLFW, \method{} ties CR-FIQA(L)'s 30\%-discard endpoint and ranks second by pAUC (70.6\% FNMR reduction). On CFP-FP it ranks second by both criteria (94.4\% reduction). These pose-focused protocols indicate transfer beyond training degradations.

\subsection{Qualitative quality rankings}
Figure~\ref{fig:quality} shows real protocol images in increasing \method{} score within each dataset. The XQLFW examples span severe blur to clearer faces; CPLFW and CFP-FP also illustrate pose variation. These selected examples illustrate score behaviour, rather than establish comparative accuracy; each method's native scores are comparable only within that method.

\begin{paperwidefigure}
\centering
\includegraphics[width=\linewidth]{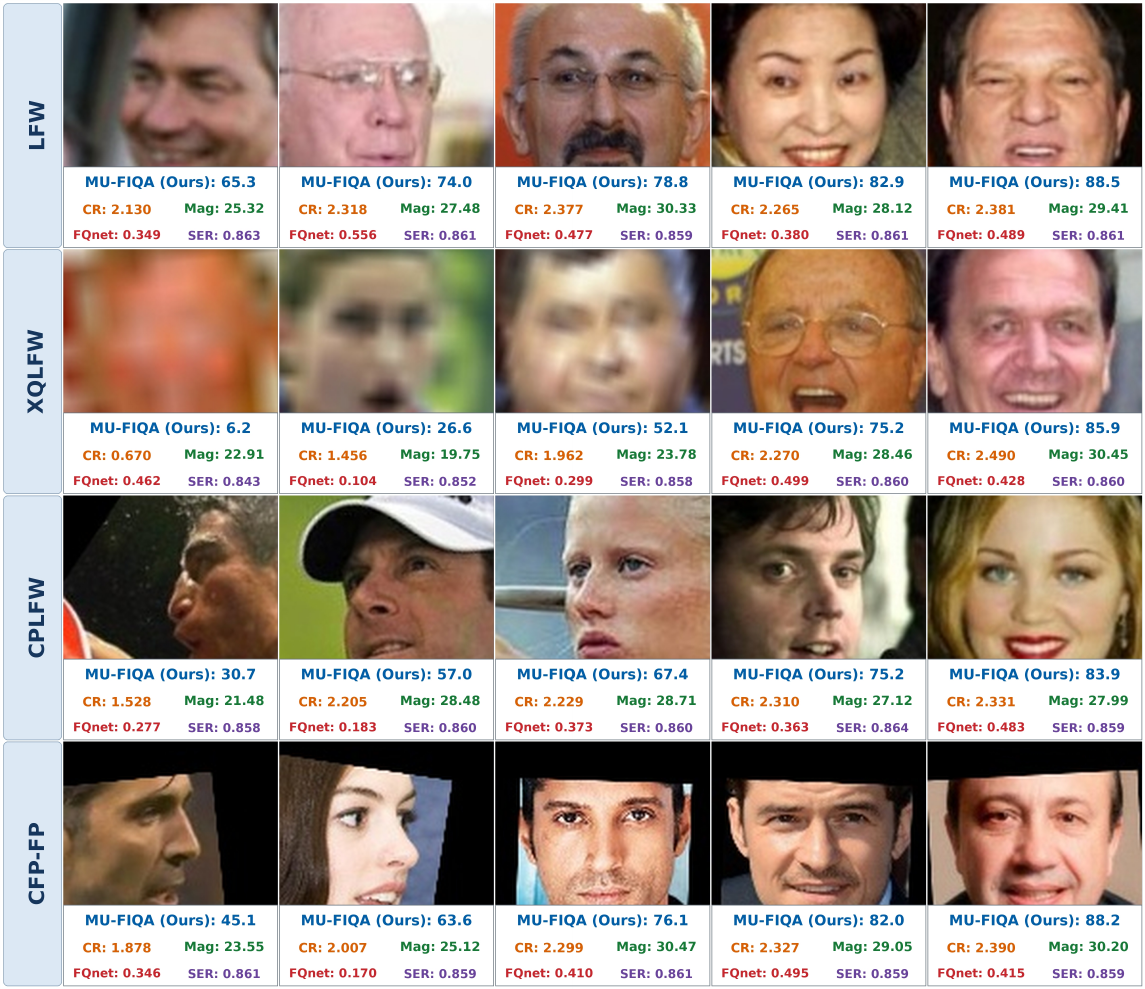}
\caption{Qualitative examples from four protocols, ordered left to right by increasing \method{} score. CR: CR-FIQA(L); Mag: MagFace; FQnet: FaceQnet-v1; SER: SER-FIQ. Scores retain method-specific scales.}
\label{fig:quality}
\end{paperwidefigure}

\section{Matcher Transfer, Ablations, and Compound Degradations}
\label{sec:camera-ready}
\subsection{Transfer beyond the teacher checkpoints}
Fixed epoch-5 EMA rankings are evaluated with MagFace iResNet-100~\cite{magface2021}, unused for targets/initialization. BGR $112\times112$ inputs scaled by $1/255$ yield normalized cosine embeddings. Pairs, minimum quality, and 31 discard points over 0--30\% are unchanged. Matcher-specific leave-one-fold-out thresholds target FMR $0.1\%$ (observed CFP-FP: $0.1143\%$).

\begin{paperwidetable}
\centering
\caption{MagFace-verifier pAUC $\downarrow$ with fixed FIQA scores. Bold: best point estimate. MagFace quality is matcher-coupled.}
\label{tab:magface-transfer}
\begin{tabular}{@{}lrrrr@{}}
\toprule
Method & LFW & XQLFW & CPLFW & CFP-FP \\
\midrule
MU-FIQA & 0.024049 & \textbf{0.455441} & 0.162876 & 0.019852 \\
CR-FIQA(L) & \textbf{0.020167} & 0.458028 & \textbf{0.155738} & \textbf{0.018644} \\
SER-FIQ & 0.029488 & 0.457437 & 0.203229 & 0.042883 \\
MagFace & 0.021068 & 0.498687 & 0.176457 & 0.031905 \\
FaceQnet-v1 & 0.028792 & 0.553237 & 0.220185 & 0.066953 \\
\bottomrule
\end{tabular}
\end{paperwidetable}

Ranks remain 1/2/2/3 (XQLFW/CPLFW/CFP-FP/LFW); XQLFW FNMR falls from 53.93\% to 35.24\%. Versus CR-FIQA(L), $\Delta$ pAUC is $-0.002588$ (paired 95\% CI $[-0.004740,-0.000554]$), from 1,000 shared fold-stratified mated-pair resamples with fixed thresholds. The interval is exploratory and unadjusted; shared iResNet ancestry and unverified data overlap limit matcher-independence conclusions.

\subsection{Matched component ablations}
Four models share seed 42, eight epochs, batch 360, splits, targets, learning rates, and validation-only EMA selection (epochs 2/2/1/1); their matched control replaces the batch-120 reference. No-artifact removes the branch and three tokens; no-trajectory zeros its loss coefficient; uniform weights replace $0.5+0.5r_i$ with one, altering regression scale too.

\begin{paperwidetable}
\centering
\caption{Matched single-seed pAUC values $\downarrow$; A/M: ArcFace/MagFace. Differences are descriptive.}
\label{tab:ablations}
\begin{tabular}{@{}lrrrr@{}}
\toprule
Variant/verifier & LFW & XQLFW & CPLFW & CFP-FP \\
\midrule
Full/A & 0.024467 & 0.227445 & 0.088482 & 0.008507 \\
No artifact/A & 0.024393 & 0.225623 & 0.087882 & 0.008274 \\
No trajectory/A & 0.024182 & 0.215511 & 0.087879 & 0.008521 \\
Uniform weights/A & 0.024821 & 0.216409 & 0.086700 & 0.008299 \\
\midrule
Full/M & 0.024356 & 0.462383 & 0.165260 & 0.020746 \\
No artifact/M & 0.024219 & 0.459840 & 0.162866 & 0.019821 \\
No trajectory/M & 0.024071 & 0.455610 & 0.162400 & 0.020817 \\
Uniform weights/M & 0.024620 & 0.455557 & 0.161749 & 0.020721 \\
\bottomrule
\end{tabular}
\end{paperwidetable}

Removing artifacts lowers pAUC in all eight comparisons; removing trajectory loss or using uniform weights improves six each, worsening CFP-FP/LFW, respectively. These estimates favour simpler variants. Teacher-only targets, recognition-stream removal/initialization, simpler fusion, and separate ranking/correlation/uncertainty-loss removals remain untested; one seed leaves training variability unresolved.

\subsection{Held-out compound-corruption stress tests}
Frozen MU-FIQA is tested on XQLFW under prespecified blur ($\sigma=2$) then JPEG Q30, or brightness factor 0.55 then JPEG Q30. Both pair members are transformed. Condition-specific ArcFace embeddings/thresholds use unchanged EDC, without retraining or test-based selection.

\begin{paperwidetable}
\centering
\caption{Compound XQLFW: fractional pAUC, 95\% CI (1,000 fold-stratified pair resamples), and FNMR at 0/30\% discard.}
\label{tab:compound}
\begin{tabular}{@{}lrrrr@{}}
\toprule
Condition & pAUC $\downarrow$ & 95\% CI & FNMR$_0$ & FNMR$_{30}$ $\downarrow$ \\
\midrule
Clean & 0.216993 & [0.1995,0.2340] & 0.3113 & 0.1171 \\
Blur+JPEG & 0.330354 & [0.3116,0.3491] & 0.4083 & 0.2414 \\
Dark+JPEG & 0.327586 & [0.3089,0.3456] & 0.4050 & 0.2362 \\
\bottomrule
\end{tabular}
\end{paperwidetable}

Absolute errors increase, while 30\% discard reduces FNMR by 40.87\%/41.68\%. Rejection remains useful in these two synthetic compositions; single-operator controls, comparative baselines, other matchers, and real-world compositions are untested.

\noindent\textbf{Tradeoffs and scope.}
CR-FIQA(L) leads three benchmarks with both matchers. Training requires identity labels/offline teachers, but no manual quality scores; inference is teacher-free. Matched costs, controlled/ICAO capture, ISO conformance, and demographic robustness remain unevaluated; pair bootstraps omit identity/threshold/seed uncertainty.

\section{Conclusion}
\method{} predicts face-image recognition utility from calibrated AdaFace/ArcFace verification margins, combining an identity-disjoint curriculum of 1.2 million deterministic degradations with a dual-stream statistical-token Transformer. Teacher agreement weights supervision; five objectives train quality and uncertainty prediction, while inference requires only one aligned image and no teachers or manual quality scores.

Without benchmark retraining, \method{} ranks first by pAUC on XQLFW, second on CPLFW/CFP-FP, and third on LFW. At 30\% discard, FNMR decreases by 62.4\%, 70.6\%, and 94.4\% on XQLFW, CPLFW, and CFP-FP. These ranks transfer to MagFace; qualitative examples illustrate score behaviour across blur and pose. Two held-out compound-corruption tests retain useful rejection despite increased errors. CR-FIQA(L) nevertheless leads three benchmarks, and matched single-seed ablations often favour simpler variants, leaving individual component necessity unestablished.

The results support further study of verification-margin supervision for utility ranking. Priorities are simpler predictors, multi-seed validation, isolated teacher/initialization effects, independent matchers, real compound degradations, controlled capture, demographic robustness, and matched efficiency measurements. Shared recognizer ancestry and pair-bootstrap uncertainty limit broader conclusions.

\FloatBarrier
\bibliographystyle{IEEEtran}
\bibliography{references}
\end{document}